\documentclass{pinepaper}

\title{\textbf{WorldPACE}: Physically Aligned Post-Training for Reliable World Modeling}

\author[1]{Yuquan Xue}
\author[1]{Chuanrui Zhang}
\author[2,3]{Zhiliang Zhu}
\author[1]{Zhirui Fang}
\author[1]{Jinwei Liu}
\author[3]{Baorui Ma}
\author[1]{Ziwei Wang\textsuperscript{\textdagger}}

\affil[1]{Nanyang Technological University}
\affil[2]{Harbin Engineering University}
\affil[3]{Noetix Robotics}

\date{\small \textsuperscript{\textdagger}Corresponding author.}

\papervenue{Preprint}
\paperdate{\today}
\projectpage{https://xxreinsno.github.io/worldpace/}
\correspondence{\href{mailto:yuquanxue9@gmail.com}{yuquanxue9@gmail.com}}
\begin{document}
\makepinetitle

\begin{pineabstract}
World models are rapidly emerging as a foundation for embodied intelligence, enabling candidate robot behaviors to be simulated and evaluated.
However, perceptually realistic prediction do not guarantee physically fidelity: current models frequently hallucinate contact dynamics, object state transitions, and task execution boundaries.
Existing methods provide limited supervision of how real dynamics evolve and insufficiently constrain physical consistency.
Therefore, we present \textbf{WorldPACE}, a post-training framework for reliable world models to align future prediction with consistent and physically feasible dynamics.
Specifically, to ensure effective enhancement on physical consistency, WorldPACE perform \textbf{value-guided calibration}, which steers a frozen policy toward different interactions to calibrate corresponding physical outcomes. 
Furthermore, we train the world model via \textbf{physical aligned self-forcing} to eliminate prediction bias, while grounded feature alignment anchors spatial structure and movement to real observations.
By coupling guided physical experiences with grounded self-forcing training, WorldPACE preserves physical fidelity across long-horizon predictions effectively.
Evaluations on WorldArena~2.0 and real-world manipulation scenarios demonstrate superior physical and perceptual prediction quality, achieving a \textbf{38\%} higher score overall and {50\%} in out-of-distribution settings.
\end{pineabstract}


\section{Introduction}
\begin{figure*}[t]
    \centering
    \includegraphics[width=1.0\linewidth]{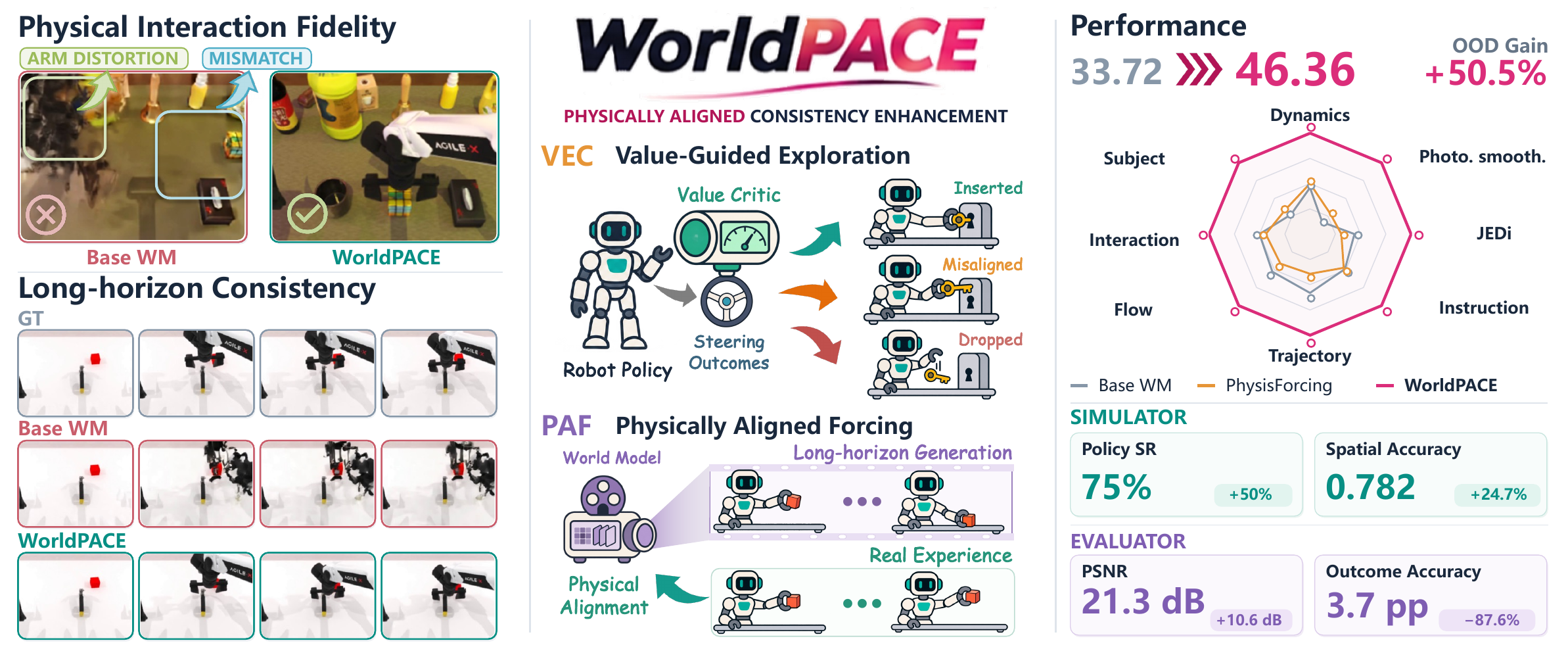}
    % \vspace{-2mm}
    \caption{\textbf{WorldPACE Overview.} WorldPACE combines value-guided experience calibration (VEC) with physically aligned forcing (PAF), improving physical interaction fidelity, long-horizon consistency, and downstream world-model utility.
    }
    \label{fig:teaser}
    \vspace{-0.4cm}
\end{figure*}

World models are increasingly becoming a foundation for physical AI, learning how real-world evolves and generating predictive physical dynamics~\cite{worldarena2026,worldvla2025,vlarft2025}.
This capability is particularly consequential for robotic manipulation, where a world model must serve as both a simulator of action-conditioned dynamics and an evaluator of whether an intended interaction will succeed~\cite{wmpo2026,rise2026,vlaw2026,worldsample2026,world4rl2026}.
For these predictive roles, reliable world modeling demands high fidelity to physical outcomes.
However, current world models frequently hallucinate physically impossible and visually inconsistent dynamics~\cite{sc3eval2026}. 
Crucially, these hallucination accumulates rapidly over extended predictions: a slight prediction error corrupts downstream interaction states, ultimately altering entire task outcomes~\cite{wbench2026}. 
These failures are exacerbated by the limited diversity of interactions in expert demonstrations and by training regimes without physical alignment~\cite{hallucination2026}. 
Consequently, the fundamental challenge lies in preventing physical outcome drift under continuous prediction and this raises a central question: \textbf{How can world models remain consistent in physical dynamics throughout robotic interactions?}

Recent progress approaches this fundamental challenge along two major fronts: enhancing physical feedback from interaction experience and reinforcing sequence stability across extended horizons. 
On one hand, emerging methodologies seek to expand action coverage, utilizing active exploration, intervention effects, or reward-driven supervision to align predicted physical outcomes with ground-truth execution~\cite{worldsync2026,pavxplorerl2026,hallucination2026}. 
On the other hand, advances in causal sequence modeling and self-conditioned training aim to mitigate long-horizon exposure bias, bridging the discrepancy between offline recorded histories and online recursive generation~\cite{diffusionforcing2024,selfforcing2025,arforcing2026}. 
However, these two paradigms remain largely decoupled.
While physical feedback sharpens intervention accuracy, its efficacy rapidly deteriorates as errors recursively propagate over auregressive predictions. 
Conversely, techniques optimizing temporal coherence can generate visually stable trajectories, yet they often fail to preserve essential contact dynamics, object states, or action-induced physical changes~\cite{physisforcing2026, worldalign2026}. 
Consequently, a fundamental gap lies in calibrated dynamics in real interaction outcomes while maintaining temporal fidelity under self-conditioned rollouts.
We therefore seek a post-training approach that combines physically calibrated interactions with long-horizon temporal fidelity.

In this paper, we introduce \textbf{WorldPACE} (World model Alignment for Consistency Enhancement), a post-training framework for realiable world models that implements physical consistency alignment in robotic manipulation scenarios.
As illustraed in Fig.~\ref{fig:teaser}, WorldPACE comprises two complementary components.
% \textbf{Value-Guided Experience Calibration (VEC)} steers a frozen policy toward feasible yet challenging interactions and executes them to obtain paired action trajectories and their physically observed outcomes, supplying targeted supervision beyond successful demonstrations.
\textbf{Value-Guided Experience Calibration (VEC)} steers a frozen policy via Q-value guidance toward feasible yet challenging interactions and executes for these trajectories, providing the world model with calibrated evidence beyond expert demonstrations.
To preserve these physical consequences throughout extended prediction, we further propose \textbf{Physically Aligned Forcing (PAF)}, 
% To further turn these experiences into reliable long-horizon prediction, we propose \textbf{Physically Aligned Forcing (PAF)}.
which leverages self-forcing paradigm to expose the model to its own generated  context, directly confronting the accumulated errors encountered during long-horizon simulation.
Crutially, we integrate motion-grounded feature alignment into this forcing process, constraining both local visual representations and their temporal differences against features extracted from ground-truth observations.
Together, these components preserve the fidelity over long-horizon rollouts while keeping physically consistent for more reliable future prediction.
We evaluate WorldPACE on WorldArena~2.0~\cite{worldarena202026} and real-world scenarios, examining both our method's prediction fidelity, and its downstream utility as a learned simulator and evaluator.

Our contributions are summarized as follows:
\begin{itemize}
    \item We introduce WorldPACE, a physically aligned post-training framework that implements physical consistency alignment for reliable world models.
    \item We design a physical experience calibration mechanism that uses value-guided action steering to gather challenging interactions with observed physical outcomes.
    \item We propose a self-forcing training mathod that mitigates long-horizon drifting and anchors spatial structure and motion to real-world through grounded feature alignment.
    \item We perform extensive evaluations on WorldArena~2.0 and real-world robotic scenarios, establishing WorldPACE's superior utility as a reliable simulator and evaluator.
\end{itemize}

\section{Related Work}

\subsection{World Models for Robotic Manipulation}

Video-generative world models are increasingly being developed as interactive predictive environments for embodied agents~\cite{motus2026,worldgym2026,dworldeval2026,wovr2026}.
General-purpose simulators such as Genie~3 and Genie~4 demonstrate controllable visual dynamics, while LingBot-World extends open video-based simulation to long-duration, real-time interaction~\cite{genie32025,genie42026,lingbotworld2026}.
Large video foundation models provide transferable generative priors: Wan~2.2 offers scalable video diffusion, Cosmos-Predict2.5 supports flow-based world prediction with robot-specific action conditioning, and Cosmos~3 unifies video and action generation within an omnimodal architecture~\cite{wan2025,cosmos252025,cosmos32026}.
For robotic manipulation, Ctrl-World enables fine-grained, multi-view policy rollouts with long-horizon memory~\cite{ctrlworld2025}. 
As these models become candidate simulators and evaluators, assessing physical fidelity beyond appearance becomes essential.
WBench and the WorldArena series evaluate perceptual and functional utility, while RoboWM-Bench diagnoses manipulation-specific physical failures; SC3-Eval further develops consistency-based world-model evaluation of robot policies~\cite{worldarena2026,worldarena202026,wbench2026,robowmbench2026,sc3eval2026}.
Together, these works establish the importance of faithfully predicting manipulation outcomes.

\subsection{Post-Training for World Models}
Video-generation methods underlying world models have increasingly addressed long-horizon prediction.
Diffusion Forcing introduces causal diffusion sequence modeling, while Self Forcing and AR Forcing train with model-generated histories, and Causal Forcing improves autoregressive video distillation~\cite{diffusionforcing2024,selfforcing2025,causalforcing2026,arforcing2026}.
However, reducing temporal drift alone does not guarantee physically faithful interaction outcomes.
To improve action fidelity, WorldSync expands interaction coverage and aligns predicted intervention effects with observed outcomes, while PAVXploreRL and DreamTrue explore reward-based post-training with diverse or counterfactual actions~\cite{worldsync2026,pavxplorerl2026,worldcompass2026}.
PhysisForcing and WorldAlign further strengthen physical consistency through feature-level supervision and world-prior rewards~\cite{physisforcing2026,worldalign2026}.
Nevertheless, broader action coverage or improved local consistency does not necessarily preserve correct physical dynamics when prediction errors accumulate under self-generated contexts.
WorldPACE addresses this challenge by coupling value-guided acquisition of executed interaction outcomes with physically grounded self-conditioned post-training, aligning manipulation dynamics throughout long-horizon world-model rollouts.

\section{Method}

\begin{figure*}[t]
    \centering
    \includegraphics[width=1.0\linewidth]{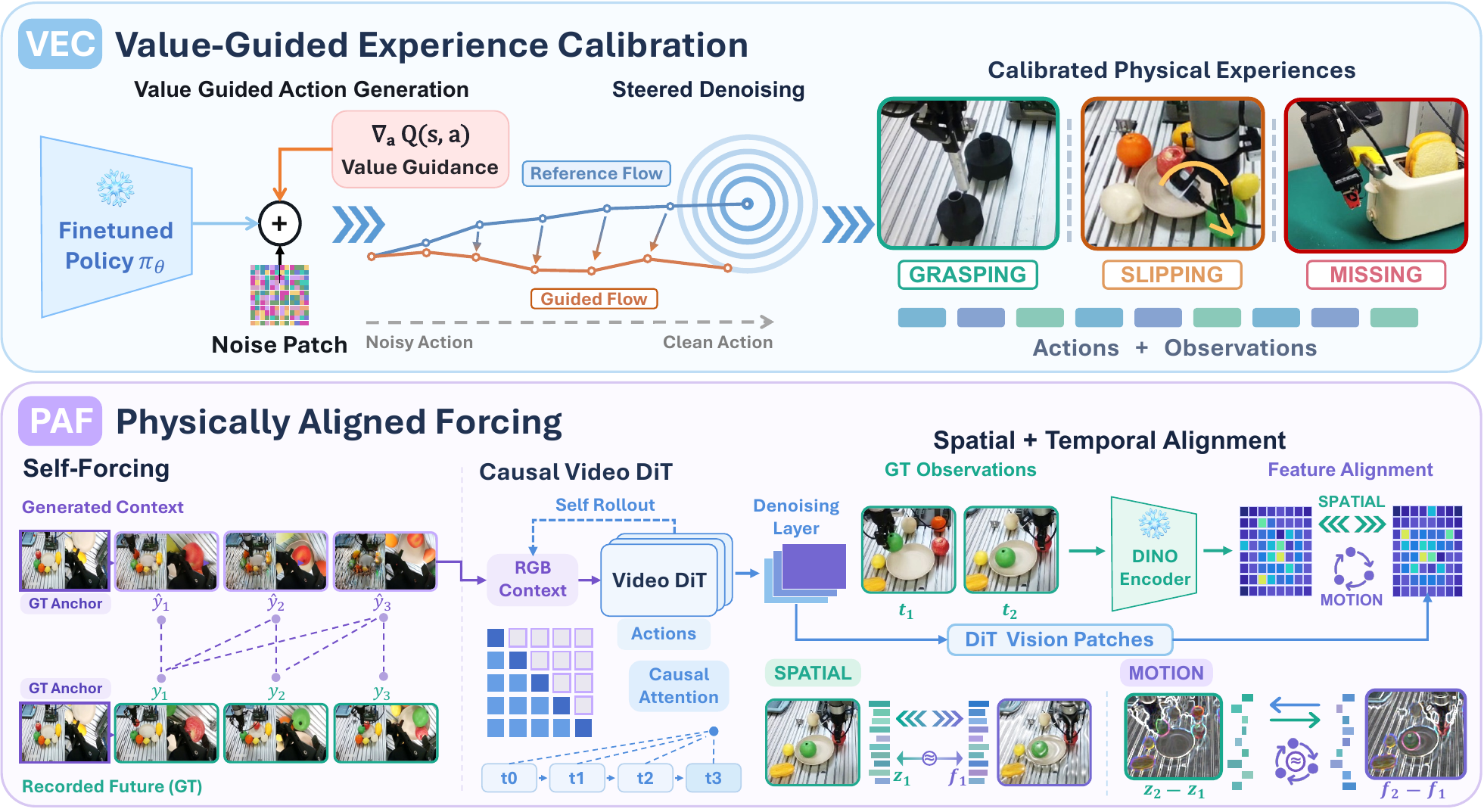}
    % \vspace{-0.2cm}
    \caption{\textbf{WorldPACE Pipeline.}
    VEC collects informative physical interactions through value-guided exploration, while PAF integrates self-forcing with spatial and motion alignment to preserve physical consistency during prediction.
    }
    \label{fig:pipeline}
    \vspace{-0.4cm}
\end{figure*}

\subsection{Problem Formulation}
\label{sec:problem}

We consider a world model (WM) that predicts the evolution of a physical environment for robotic manipulation under specified action sequences.
Let $o_t$ and $a_t$ denote the visual observation and executed action at time $t$, respectively. 
Given an observation context $C_t$ and a candidate action sequence $A_t$, a WM predicts the corresponding future observations:
\begin{equation}
    \hat O_t \sim p_\theta(\cdot\mid C_t,A_t),
    \label{eq:wm_prediction}
\end{equation}
where $\hat O_t=\hat o_{t+1:t+H}$ represents an $H$-step predicted trajectory. 
This formulation supports two closely related uses: simulating how an environment responds to actions and evaluating the outcomes of candidate manipulation behaviors.
In both cases, a plausible video is insufficient if its predicted contacts, object transitions, or task outcome differ from what would actually occur.

In ordinary manipulation settings, world models are primarily trained on expert demonstrations $D_{\mathrm{exp}}$, whose data expansion only concentrates on limited scenarios. 
Consequently, the training distribution provide limited evidence about the physical consequences of challenging or unsuccessful interactions.
% When deployed as simulators or evaluators, WMs will be queried under a broader distribution received comparatively little supervision, thus producing visual hallucinations outside its observed support.
Moreover, conventional supervised learning conditions predictions on recorded observations, whereas extended simulation repeatedly conditions on the WM's own outputs.
These limitations jointly lead to \textbf{physical outcome drift}: small inaccuracies in local interactions propagate into later states and may alter the predicted result of a manipulation task.
To characterize this challenge, we consider the discrepancy between an unrolled prediction $C_{t-1}$ and the corresponding executed trajectory $O$:
\begin{equation}
    \mathcal E_{\mathrm{drift}}(\theta)
    =\mathbb E\!\left[
      \sum_{h=1}^{H}
      d\;(p_\theta(\cdot\mid C_{t-1},a_h),\;o_h)
    \right]
    \label{eq:physical_gap}
\end{equation}
where $d$ measures discrepancies in physical outcomes drifting from ground truth, and $C_{t-1}$ is generated context recursively using the model's preceding predictions. 
Our goal is to reduce this long-horizon physical prediction discrepancy by improving both the interaction evidence available for learning and the fidelity of prediction under self-generated contexts.

% To characterize the resulting generalization challenge, let $\mathcal R(\theta;d)$ denote the expected discrepancy between predicted and observed outcomes under an interaction distribution $d$. We define the \emph{generalization gap} as
% \begin{equation}
% \begin{aligned}
%     \mathcal G_{\mathrm{OOD}}(\theta)
%     &=\mathcal R(\theta;d_{\mathrm{ood}})
%       -\mathcal R(\theta;d_{\mathrm{exp}}),\\[-1pt]
%     \mathcal R(\theta;d)
%     &=\mathbb E_{(c,a,y)\sim d,\,\hat y\sim p_\theta(\cdot\mid c,a)}
%       \big[\ell_{\mathrm{out}}(\hat y,y)\big],
% \end{aligned}
% \label{eq:ood_gap}
% \end{equation}
% where $y$ is the realized future and $\ell_{\mathrm{out}}$ represents an outcome-sensitive prediction discrepancy. This formulation characterizes the target behavior rather than prescribing an additional training loss. Limited coverage of $d_{\mathrm{ood}}$ makes direct optimization of its risk impractical, while recursive conditioning on imperfect predictions can further amplify errors. Our objective is therefore to reduce OOD prediction error and its excess over expert-distribution error, without sacrificing reliable predictions on demonstrated interactions.

\subsection{WorldPACE Overview}
\label{sec:overview}

We present WorldPACE, a physically aligned post-training framework for reliable world models.
% Our central observation is that neither a larger training set nor more visually consistent generation necessarily yields accurate predictions of unseen physical outcomes.
% Starting from a pretrained world model $p_{\theta_0}$ and a frozen action policy $\pi$, WorldPACE consists of two complementary components. 
% The fundamental idea is that the two sources of error in Eq.~\eqref{eq:physical_gap} must be addressed together: a WM needs evidence of what actually happens under challenging actions, and it must preserve these consequences when generating from its own imperfect history.
The basic idea is \textbf{Alignment for Consistency Enhancement}: executed action-observation pairs provide reference evidence for how a WM should predict and maintain consistency during long-horizon prediction.
% Effective generalization instead requires access to challenging interactions together with their realized consequences, followed by training that preserves this evidence during future prediction.
This addresses the two coupled sources of drift in Eq.~\eqref{eq:physical_gap}: insufficient evidence of challenging physical consequences and imperfect preservation of those consequences under self-generated prediction contexts.

As illustrated in Fig.~\ref{fig:pipeline}, WorldPACE contains two successive components.
\textbf{VEC}  elicits feasible yet challenging interactions from a frozen policy and records their executed consequences, yielding calibrated world-model training experiences $\mathcal D_{\mathrm{cal}}$.
\textbf{PAF} then post-trains the WM on $\mathcal D_{\mathrm{exp}}\cup\mathcal D_{\mathrm{cal}}$, coupling self-forcing training with observation-grounded supervision of local structure and motion.
% VEC enriches the available physical evidence; PAF teaches the WM to retain that evidence over extended predictions. 
VEC extends the physical evidence beyond expert behavior, while PAF encourages the WM to reproduce that evidence when its predictions evolve under imperfect histories. 
Together, they directly target the drifting error from the data and learning perspectives, respectively.

\subsection{Value-Guided Experience Calibration}
\label{sec:vec}

% 更少样本；性能提升；用同样的一批数据测评不同的policy

\textbf{Value-guided interaction steering.}
Expert demonstrations provide a useful action prior but underrepresent deviations that reveal the consequences of unsuccessful or imperfect manipulation. 
A direct approach to expanding expert demonstrations is to perturb their actions, but indiscriminate perturbations do not reveal informative changes in the environment and will destroy the consistency of dynamics.
Another approach is to rollout trajectories, but since both the policy and WM are trained on the same expert data, their prediction distributions are inherently similar, failing to expose them to unseen scenarios.
We instead use the action-value landscape to construct targeted deviations from a robotic policy.
Inspired by Q-Guided Flow~\cite{qgf2026}, which guides flow-based sampling toward higher-value actions, VEC reverses the purpose of value guidance to seek lower-value, failure-prone interactions as informative examples for world-model learning.

Let $v_\pi(z,u\mid s)$ denotes the velocity of a frozen flow policy at sampling state $z$ and time $u$, with $u$ decreasing from noise to a clean action. 
Let $Q(s, a)$ and $\tilde a$ be an action-value critic trained from demonstrations and an estimate of the corresponding clean action. 
We modify the sampling field as
\begin{equation}
    v_{\mathrm{vec}}(z,u\mid s)=v_{\pi}(z,u\mid s)+\eta\,\nabla_a Q(s,\tilde a).
    \label{eq:vec_guidance}
\end{equation}
Since the flow is integrated from larger to smaller $u$, this guidance biases the sampled actions toward lower estimated value, while the critic is evaluated on an estimated denoised action.
Importantly, the policy remains frozen and model-agnostic: it supplies a structured action prior, while value guidance steers its samples toward challenging behaviors.
% The value signal is only used to induce behavioral deviations, not as a calibrated estimate of WM uncertainty or an oracle for prediction error.

\textbf{Calibration through observed outcomes.} % TODO: need guidance weight proof/claim
% Value-based steering identifies candidate interactions, but their true physical consequences can only be established through execution. 
To obtain true physical consequences, the guided action sequences are executed in the target environment, where we record both applied actions and their corresponding observations 
% This distinction is essential: low-value guidance identifies candidate interactions, but only actual execution reveals whether the anticipated contact, failure, or object displacement occurred.
The resulting $\mathcal D_{\mathrm{cal}}$ therefore contains paired action-outcome trajectories.
% In contrast to collecting additional successful demonstrations alone, these trajectories expose the WM to physically realized alternatives that are underrepresented in $d_{\mathrm{exp}}$.
Combining these calibrated experiences $\mathcal D_{\mathrm{cal}}$ with the original demonstrations $\mathcal D_{\mathrm{exp}}$ gives the WM both familiar successful interactions and physically observed deviations. 
In this way, VEC targets the first source of physical outcome drift: insufficient supervision of the interactions a simulator must faithfully represent.

\providecommand{\good}[1]{\textbf{#1}}
\providecommand{\groupfont}{\bfseries\scriptsize}

\begingroup
\definecolor{WPBand}{HTML}{EDF5EF}
\definecolor{WPAccent}{HTML}{DEF0E4}
\definecolor{WPDeep}{HTML}{245A42}
\providecommand{\wpbig}[1]{\cellcolor{WPAccent}\textbf{#1}}
\providecommand{\wppartial}[1]{\colorbox{WPAccent}{\textbf{#1}}}
\begin{table*}[t]
\centering
\caption{\textbf{World-model prediction fidelity on WorldArena 2.0.} Each cell reports All/OOD scores. \textbf{Bold} indicates improvements over the corresponding backbone baseline, while green shading highlights substantial gains.}
\vspace{-2mm}
\label{tab:main_scores}
\setlength{\tabcolsep}{1.65pt}
\renewcommand{\arraystretch}{1.12}
\fontsize{8.8}{10.4}\selectfont
\resizebox{0.995\textwidth}{!}{%
\begin{tabular}{@{}lcccccccc@{}}
\toprule
& \multicolumn{1}{c}{\textbf{Ctrl-World}} & \multicolumn{1}{c}{\textbf{Cosmos 2.5}} & \multicolumn{2}{c}{\textbf{Wan 2.2}} & \multicolumn{4}{c}{\textbf{Cosmos 3}} \\
\cmidrule(lr){2-2}\cmidrule(lr){3-3}\cmidrule(lr){4-5}\cmidrule(l){6-9}
\textbf{Metric (ALL/OOD) $\uparrow$} & Base & Base & Base & \textbf{WorldPACE} & Base & PhysisForcing & PAVXploreRL & \textbf{WorldPACE} \\
\midrule
\rowcolor{WPBand}\multicolumn{9}{@{}l@{}}{\strut\textcolor{WPDeep}{\textbf{COMPOSITE}}} \\
\textbf{Overall} & 46.9/50.3 & 45.8/49.6 & 36.8/38.8 & \wpbig{49.0/52.0} & 33.0/33.3 & 32.4/32.3 & 26.9/25.8 & \wpbig{46.4/50.1}  \\
\addlinespace[1pt]\midrule
\rowcolor{WPBand}\multicolumn{9}{@{}l@{}}{\strut\textcolor{WPDeep}{\textbf{PHYSICAL INTERACTION}}} \\
Interaction quality & 39.2/44.4 & 40.0/46.1 & 32.6/36.5 & \wpbig{42.2/48.0} & 23.0/24.0 & 20.2/20.3 & 20.0/20.0 & \wpbig{46.0/52.8}  \\
Trajectory accuracy & 6.9/8.0 & 11.4/14.0 & 9.4/12.0 & \textbf{9.5}/11.6 & 10.8/13.2 & 7.3/8.6 & 1.2/1.2 & \wpbig{18.5/22.6}  \\
Instruction following & 30.5/33.5 & 30.2/33.6 & 28.6/31.5 & \wpbig{33.2/37.3} & 20.8/21.1 & 20.0/20.0 & 20.0/20.0 & \wpbig{42.4/49.1}  \\
Perspectivity & 73.5/74.9 & 76.4/75.5 & 79.8/77.9 & \textbf{80.2}/\textbf{78.1} & 62.0/56.0 & 65.0/58.4 & 68.4/63.7 & \wpbig{80.6/80.3}  \\
\addlinespace[1pt]\midrule
\rowcolor{WPBand}\multicolumn{9}{@{}l@{}}{\strut\textcolor{WPDeep}{\textbf{SPATIAL AND GEOMETRIC CONSISTENCY}}} \\
Subject consistency & 54.5/69.5 & 46.4/60.2 & 11.2/14.6 & \wpbig{60.0/72.2} & 10.4/13.5 & 13.2/16.0 & 0.7/0.8 & \wpbig{38.6/49.5}  \\
Background consistency & 58.6/74.9 & 51.0/66.2 & 11.9/15.7 & \wpbig{65.8/79.7} & 12.2/15.8 & 14.7/17.8 & 0.8/0.9 & \wpbig{42.0/53.9}  \\
Depth accuracy & 87.2/86.3 & 86.2/83.7 & 88.9/86.4 & 86.0/83.6 & 90.9/89.4 & 91.0/89.6 & 84.0/80.1 & 86.6/84.7  \\
Semantic alignment & 85.9/86.4 & 87.1/88.0 & 86.5/88.0 & \textbf{87.2}/\textbf{88.1} & 86.2/86.3 & 85.7/86.6 & 83.9/84.3 & \textbf{88.1}/\textbf{89.1}  \\
\addlinespace[1pt]\midrule
\rowcolor{WPBand}\multicolumn{9}{@{}l@{}}{\strut\textcolor{WPDeep}{\textbf{TEMPORAL DYNAMICS}}} \\
Dynamic degree & 15.4/18.5 & 13.0/16.4 & 5.2/6.6 & \wpbig{19.2/23.4} & 5.3/6.6 & 5.8/6.9 & 0.9/0.9 & \wpbig{11.6/14.3}  \\
Flow score & 6.4/7.4 & 6.2/8.0 & 2.1/2.8 & \wpbig{11.6/14.7} & 3.7/4.3 & 2.9/3.2 & 0.4/0.5 & \textbf{7.1/9.0}  \\
Photometric smoothness & 51.5/61.3 & 37.7/47.3 & 15.8/20.1 & \wpbig{34.3/35.4} & 4.4/5.2 & 7.4/9.1 & 4.1/3.9 & \wpbig{26.1/31.3}  \\
Motion smoothness & 57.1/61.5 & 58.5/63.2 & 43.9/46.5 & \wpbig{62.6/69.2} & 59.8/64.3 & 58.0/62.2 & 35.6/34.7 & 51.7/56.0  \\
\addlinespace[1pt]\midrule
\rowcolor{WPBand}\multicolumn{9}{@{}l@{}}{\strut\textcolor{WPDeep}{\textbf{PERCEPTUAL AND DISTRIBUTIONAL FIDELITY}}} \\
Image quality & 38.1/33.2 & 35.2/32.8 & 35.8/29.5 & \textbf{38.1}/\textbf{33.0} & 36.0/32.1 & 34.3/29.0 & 36.9/31.7 & \textbf{39.1}/\textbf{34.1}  \\
Aesthetic quality & 38.9/37.2 & 36.7/35.6 & 41.1/39.5 & 38.7/37.6 & 35.9/33.3 & 37.0/34.3 & 34.6/31.1 & \textbf{39.8}/\textbf{37.5}  \\
JEDi similarity & 60.5/58.2 & 70.5/74.0 & 58.9/74.8 & \wppartial{66.9}/68.1 & 34.0/34.2 & 23.9/22.1 & 12.0/13.9 & \wpbig{77.5/87.3}  \\
\bottomrule
\end{tabular}%
}
\vspace{-0.4cm}
\end{table*}
\endgroup

% physical dynamics calibration

\subsection{Physically Aligned Forcing}
\label{sec:paf}

% 长视频生成能力的
% forcing与grounding的结合
% rolling diffusion

Even with calibrated interaction data, a WM trained without self-context training and physical alignment may fail once its own prediction errors. 
We therefore introduce \textbf{Physically Aligned Forcing}, which combines self-conditioned causal prediction with motion-grounded feature alignment.
The former exposes the model to the histories encountered during unrolled simulation; the latter anchors predictions made under these histories to the observed physical outcomes provided by VEC and the original demonstrations.

\textbf{Self-conditioned causal prediction.}
Conventional supervised prediction predominantly uses recorded visual histories, whereas long-horizon simulation repeatedly conditions on the WM's own imperfect outputs. 
Following the motivation of self-forcing~\cite{selfforcing2025,arforcing2026}, we replace part of the recorded visual context with temporally corresponding frames generated by the WM itself.
Given $C$ for the recorded context and $\hat C$ for the generated one, the effective training context is
\begin{equation}
    \tilde C=\mathcal M\big(C,\operatorname{sg}(\hat C)\big),
    \label{eq:paf_context}
\end{equation}
where $\mathcal M$ mixes observed and generated histories and $\operatorname{sg}$ denotes stop-gradient.
The real initial observation provides a stable anchor, while the prediction targets remain the recorded future.
When the generated overlap is excessively inconsistent, the real context is retained to avoid learning from implausible conditioning.
% Unlike fully synthetic self-forcing training, this design introduces prediction imperfections while preserving outcome-grounded supervision.
We further adopt temporally causal attention for visual-action representations so that each predicted temporal block relies on available history and action information.
Consequently, this training process directly exposes the WM to errors that would appear during long-horizon inference, and self-forcing make the post-training process closer to recursive inference settings.

% Given two temporally overlapping segments of a recorded trajectory, the WM first predicts an earlier segment from a real initial observation and the associated actions. 
% Its generated frames then supply part of the conditioning history for the subsequent segment. 
% Abstractly, the training context becomes
% \begin{equation}
%     \bar c_t=\mathcal M\!\left(c_t,\operatorname{sg}[\hat c_t]\right),
%     \label{eq:gcf_context}
% \end{equation}
% where $\mathcal M$ substitutes temporally matched generated observations for part of the recorded context, and $\operatorname{sg}$ stops gradients through the auxiliary generation. The initial real observation remains an anchor, and the prediction targets remain the \emph{actual} recorded future. When the generated overlap is excessively inconsistent, the real context is retained to avoid learning from implausible conditioning. Unlike fully synthetic self-training, this design introduces prediction imperfections while preserving outcome-grounded supervision.

% We additionally impose causal temporal attention on the joint visual-action representations, allowing each predicted temporal group to access its available history and corresponding action information, but not future visual observations. This follows the latent-group causality of the MoT world-model backbone~\cite{nvidia2026cosmos3}. Together, causal attention and generated-history conditioning make the post-training process closer to recursive inference, while the real targets prevent generated errors from becoming their own supervision.

\textbf{Motion-grounded feature alignment.}
Self-forcing reduces the discrepancy between training and inference contexts, but it does not determine whether the model preserves the physical details that matter for manipulation. 
The standard flow-matching objective supervises generative dynamics without explicitly emphasizing local object structure or the changes induced by contact and motion.
To reinforce physical correspondence, we align the visual representations during the forcing process with dense features extracted from recorded observations by a frozen DINO encoder~\cite{dinov3}.
Let $F_\theta$ denote the projected WM features and $F^*$ the aligned reference features.
Spatial alignment encourages correspondence in local object configurations, whereas temporal alignment compares their feature changes $\Delta F_\theta$ and $\Delta F^*$, emphasizing the evolution of interaction-relevant regions. We optimize
\begin{equation}
    \mathcal L_{\mathrm{PAF}}
    =\mathcal L_{\mathrm{fm}}
    +\lambda_s\mathcal L(F_\theta,F^*)
    +\lambda_m\mathcal L(\Delta F_\theta,\Delta F^*)
    \label{eq:paf_loss}
\end{equation}
where $\mathcal L_{\mathrm{fm}}$ is the original flow-matching objective under the sampled context, and the auxiliary terms measure correspondence in spatial temporal feature differences, respectively.
The auxiliary terms play complementary roles: the former maintains correspondence with observed scene details, while the latter constrains how those details evolve across predicted interactions. 
% Importantly, these terms supervise predictions \textbf{under self-generated context}, otherwise physically incorrect local changes would propagate through time.
PAF thereby integrates causal rollout learning and grounded physical alignment into a single post-training strategy, encouraging the WM to preserve manipulation outcomes across extended simulations.

\section{Experiments}

\providecommand{\good}[1]{\textbf{#1}}
\providecommand{\groupfont}{\bfseries\scriptsize}

We evaluate whether physical consistency alignment improves both the predictive fidelity and functional reliability of learned world models. Our experiments address three research questions:
\begin{itemize}
\item \textbf{RQ1. World Model Reliability:} Does WorldPACE align predicted interaction dynamics with executed outcomes, including challenging manipulation behaviours?
\item \textbf{RQ2. World Model Utility:} Does WorldPACE improve the WM's ability to simulate manipulation dynamics and evaluate the outcomes of physical interactions?
\item \textbf{RQ3. Mechanism Analysis:} How do VEC and PAF contribute to physical consistency, and which design choices are complementary?
\end{itemize}

\begin{figure*}[t]
\centering
\includegraphics[width=\textwidth]{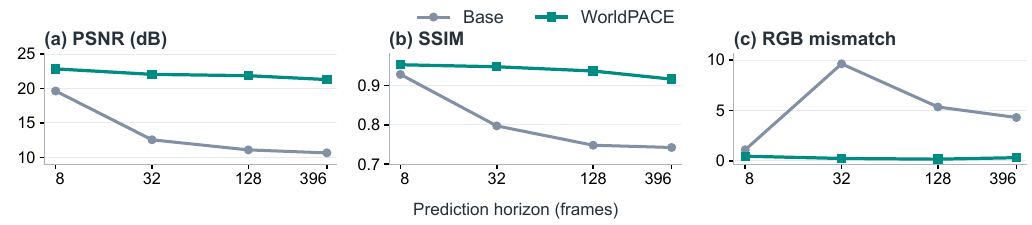}
% \vspace{-0.2cm}
\caption{\textbf{Extended prediction fidelity.} WorldPACE maintains higher visual fidelity and lower error during extended horizon.}
\label{fig:horizon}
\vspace{-0.5cm}
\end{figure*}
% 美观度，比较空

\subsection{Experimental Setup}
\label{sec:exp_setup}

\textbf{Evaluation Protocol.} We evaluate WMs by conditioning each model on the same recorded initial observations and candidate action sequences and comparing its generated future with the executed trajectory.
The main evaluation follows the WorldArena~2.0~\cite{worldarena202026} metric definitions on benchmark manipulation sequences, reporting scores over the complete evaluation set (ALL) and its out-of-distribution subset (OOD).
We report action responsiveness, spatiotemporal consistency, geometric and perceptual fidelity, and distributional agreement.

\textbf{Comparisons.} We compare conventional WM fine-tuning and WorldPACE under the same Cosmos~3~\cite{cosmos32026} backbone and evaluate PhysisForcing~\cite{physisforcing2026} and PAVXploreRL~\cite{pavxplorerl2026} implemented on this same backbone as a direct method baseline.
Wan~2.2~\cite{wan2025} provides cross-backbone adaptation results, while Cosmos-Predict-2.5~\cite{cosmos252025} and Ctrl-World~\cite{ctrlworld2025} are included as a reference world-model baseline.
We interpret cross-backbone results separately from the Cosmos~3 method comparison.
For mechanistic analysis we separately examine equal-budget single-task variants of VEC/PAF. 
Training details, metric implementations, and all supplementary settings appear in the appendix Sec.A.

\begin{table}[t]
\centering
\caption{\textbf{WM for policy learning.} Policy success rates (\%) in simulation and real-world manipulation.}
\vspace{-0.2cm}
\label{tab:policy_rl}
\renewcommand{\arraystretch}{1.15}
\setlength{\tabcolsep}{5pt}
\fontsize{9}{10}\selectfont
\begin{tabular}{@{\extracolsep{\fill}}lcccc@{}}
\toprule
& \multicolumn{1}{c}{\textbf{Simulation}} & \multicolumn{3}{c}{\textbf{Real-world manipulation}}\\
\cmidrule(lr){2-2}\cmidrule(l){3-5}
\textbf{Policy training} & Adjust Bottle & Stacking & Picking & Hanoi \\
\midrule
$\pi_{0.5}$ Baseline & 48\% & 80\% & 60\% & 20\% \\
MBRL with Base & 53\% & 80\% & 50\% & 25\% \\
MBRL with Ours & 64\% & 90\% & 75\% & 45\% \\
\bottomrule
\end{tabular}
\vspace{-0.2cm}
\end{table}

\begin{table}[t]
\centering
\caption{\textbf{WM for policy evaluation.} Predicted success rates (\%) compared with simulator ground truth.}
\label{tab:wm_evaluator}
\vspace{-0.2cm}
\begingroup
\fontsize{9}{10}\selectfont
\setlength{\tabcolsep}{3pt}
\renewcommand{\arraystretch}{1.14}
\resizebox{\columnwidth}{!}{%
\begin{tabular*}{\columnwidth}{@{\extracolsep{\fill}}lcccc@{}}
\toprule
\textbf{Policy} & \textbf{Sim. (GT)} & \textbf{Base} & \textbf{Ours} & \textbf{Rel. Acc. $\uparrow$} \\
\midrule
$\pi_0$~\cite{pi02024}     & 18\% & 51\% & \textbf{24\%} & \textbf{+66.7\%} \\
$\pi_{0.5}$~\cite{pi052025} & 48\% & 96\% & \textbf{52\%} & \textbf{+91.7\%} \\
Diffusion Policy~\cite{dp2025}           & 13\% &  5\% & \textbf{12\%} & \textbf{+92.3\%} \\
\bottomrule
\end{tabular*}%
}
\endgroup
\vspace{-0.4cm}
\end{table}

\subsection{RQ1: Reliability of World Models}
\label{sec:rq1}

% \textbf{Physical Interaction Performances.}
% Table~\ref{tab:main_scores} presents the full metric profile as paired \textbf{ALL/OOD} scores. 
% On Cosmos~3, WorldPACE raises the composite score from 33.72 to 41.78 on ALL set and from 36.14 to 50.45 on the OOD subset. 
% The larger gain on challenging interactions is also observed in an independent set of executed, value-steered trajectories (31.32 to 48.69).
% Across the combined challenging evaluation, the independently computed composite increases from 33.28 to 50.10 (\textbf{+50.5\% relative}).
% The gains are concentrated in precisely those dimensions needed for physically faithful prediction: On Cosmos~3, interaction quality rises from 21.20/22.40 to 37.20/48.80 (ALL/OOD), instruction following from 20.40/20.80 to 35.20/48.00, and trajectory accuracy from 8.07/12.60 to 14.58/23.05. 
% These improvements indicate that the generated dynamics respond more faithfully to the supplied actions, and joint improvements in these action-sensitive metrics are more informative for manipulation world models than visual appearance alone.

\textbf{Physical Interaction Performances.}
Table~\ref{tab:main_scores} compares world-model fidelity using paired \textbf{All/OOD} scores over the full evaluation and its challenging interaction subset.
On Cosmos~3, WorldPACE increases the composite from 33.03 to \textbf{46.36} over all trajectories and from 33.28 to \textbf{50.10} under challenging interactions (\textbf{+50.5\% relative}), while the OOD setting shows a consistent gain (31.32 to 48.69).
These improvements are especially pronounced in action-sensitive predictions: interaction quality rises from 23.00/24.00 to 46.00/52.80, instruction following from 20.80/21.07 to 42.40/49.07, and trajectory accuracy from 10.79/13.20 to 18.50/22.62.
This joint improvement across interaction outcomes and action following suggests the generated futures better reflect the supplied manipulations instead of merely preserving visual plausibility.

% \textbf{Improvements on Visual Consistency.}
% The composite gains reflect changes in complementary aspects of world-model prediction. On Cosmos~3, interaction quality rises from 21.20/22.40 to 37.20/48.80 (ALL/OOD), instruction following from 20.40/20.80 to 35.20/48.00, and trajectory accuracy from 8.07/12.60 to 14.58/23.05. 
% These improvements indicate that the generated dynamics respond more faithfully to the supplied actions, rather than merely rendering a plausible static scene. 
% The improved response to interventions is accompanied by substantially stronger persistence of generated scene structure: overall, subject consistency increases from 14.71 to 31.53, while background consistency rises from 17.07 to 33.43; JEDi similarity improves from 24.85 to 40.40. 
% On OOD, this trend is more significant: subject consistency increases from 28.1 to 57.2, background consistency from 32.7 to 60.7, and JEDi similarity from 31.4 to 63.1. 
% The corresponding gains across action response, scene persistence, and distributional agreement provide stronger evidence of \textbf{action-responsive consistency} than any single perceptual score.
% Together, these results identify interaction fidelity as the principal source of improvement, providing stronger evidence of visual consistency.

\begin{table}[t]
\centering
\caption{\textbf{Long-horizon prediction fidelity.} Prediction quality and motion consistency against recorded trajectories.}
\vspace{-0.2cm}
\label{tab:longdiag}
\begingroup
\fontsize{9}{10}\selectfont
\setlength{\tabcolsep}{3pt}
\renewcommand{\arraystretch}{1.14}
\resizebox{\columnwidth}{!}{%
\begin{tabular*}{\columnwidth}{@{\extracolsep{\fill}}lccc@{}}
\toprule
\textbf{Metric} & \textbf{Base} & \textbf{WorldPACE} & \textbf{Abs. $\Delta$} \\
\midrule
PSNR $\uparrow$              & 10.65 & \textbf{21.29} & \textbf{$+10.64$} \\
SSIM $\uparrow$              & 0.743 & \textbf{0.916} & \textbf{$+0.173$} \\
LPIPS $\downarrow$           & 0.480 & \textbf{0.108} & \textbf{$-0.372$} \\
Motion ratio ($\to1$)        & 5.62  & \textbf{1.22}  & \textbf{$-4.40$} \\
Spatial Acc. $\uparrow$      & 0.627 & \textbf{0.782} & \textbf{$+0.155$} \\
\bottomrule
\end{tabular*}%
}
\vspace{-0.4cm}
\endgroup
\end{table}

\begingroup
\definecolor{ABBand}{HTML}{EDF5EF}
\definecolor{ABAccent}{HTML}{DCEFE4}
\definecolor{ABDeep}{HTML}{245A42}
\providecommand{\abstrong}[1]{\cellcolor{ABAccent}\textbf{#1}}
\begin{table*}[t]
\centering
\caption{\textbf{WorldPACE ablations.} The upper and lower blocks examine VEC and PAF, respectively. \textbf{Bold} indicates the best results for each metric, while green shading highlights notable improvements.}
\vspace{-0.2cm}
\label{tab:ablation}
\vspace{2pt}
\renewcommand{\arraystretch}{1.10}
\setlength{\tabcolsep}{3.6pt}
\fontsize{9}{9}\selectfont
\begin{tabular*}{.995\textwidth}{@{\extracolsep{\fill}}lccccccc@{}}
\toprule
\textbf{Training strategy} & \textbf{Overall} & \textbf{Traj.} & \textbf{Interact.} & \textbf{Subject} & \textbf{Backgr.} & \textbf{Motion} & \textbf{JEDi} \\
\midrule
\rowcolor{ABBand}\multicolumn{8}{@{}l@{}}{\textcolor{ABDeep}{\textbf{VEC --- Experience Calibration}}} \\
Random Perturbations + PAF & 40.93 & 15.45 & 31.50 & 22.33 & 24.14 & 46.24 & 66.72 \\
Rollouts w/o VEC + SFT & 26.02 & 2.35 & 20.00 & 0.81 & 0.81 & 32.52 & 8.51 \\
Rollouts w/o VEC + PAF & 26.30 & 1.19 & 20.00 & 1.01 & 1.02 & 31.01 & 12.05 \\
VEC + SFT & 31.40 & 6.75 & 20.00 & 13.97 & 15.36 & \abstrong{69.74} & 8.13 \\
\textbf{WorldPACE (Full)} & \abstrong{57.47} & \abstrong{30.78} & \abstrong{56.22} & \abstrong{81.83} & \abstrong{88.86} & 68.26 & \abstrong{73.30} \\
\addlinespace[1pt]\midrule
\rowcolor{ABBand}\multicolumn{8}{@{}l@{}}{\textcolor{ABDeep}{\textbf{PAF --- Forcing and Physical Alignment}}} \\
Base WM & 30.03 & 8.15 & 20.00 & 6.74 & 7.50 & 63.61 & 12.37 \\
Spatial Alignment & 39.83 & 3.90 & 20.00 & 60.00 & 69.31 & 85.00 & 4.36 \\
Spatial + Motion Alignment & 42.21 & 5.97 & 20.00 & 70.72 & 82.61 & \abstrong{88.98} & 4.29 \\
Self-Forcing & 41.99 & 9.60 & 36.22 & 51.03 & 55.51 & 72.25 & 28.57 \\
% Causal Self-Forcing & 55.47 & 13.26 & \abstrong{62.16} & 80.17 & 85.68 & 62.73 & 63.88 \\
Self-Forcing + Spatial & 55.41 & 26.58 & 52.43 & 79.91 & 86.79 & 64.69 & 71.17 \\
\textbf{WorldPACE (Full)} & \abstrong{57.47} & \abstrong{30.78} & \abstrong{56.22} & \abstrong{81.83} & \abstrong{88.86} & 68.26 & \abstrong{73.30} \\
\bottomrule
\end{tabular*}
\vspace{-0.2cm}
\end{table*}
\endgroup

\textbf{Visual and Dynamics Consistency.}
Improved action response is accompanied by stronger scene persistence: subject consistency increases from 10.45/13.48 to 38.60/49.50, background consistency rises from 12.20/15.80 to 41.96/53.89, photometric smoothness improves from 4.40/5.24 to 26.05/31.25, and JEDi similarity from 33.99/34.22 to 77.48/87.34.
Beyond appearance, dynamic degree and flow score also increase (5.31/6.58 to 11.56/14.33 and 3.72/4.31 to 7.06/8.97, respectively), indicating more substantial motion in the generated interactions.
Together, gains in these metrics provide complementary evidence of physically aligned prediction.
% Depth accuracy and motion smoothness, however, decrease on Cosmos~3, indicating a trade-off between responsiveness to interventions and some geometry- or smoothness-oriented criteria.

\textbf{Baselines and Cross-Model Comparison.}
On the same action-conditioned Cosmos~3 backbone, PhysisForcing and PAVXploreRL obtain composites of 32.43/32.26 and 26.91/25.84 (All/OOD), respectively, compared with WorldPACE's \textbf{46.36/50.10}.
The difference is particularly marked in interaction quality (20.20/20.27 and 20.00/20.00 versus 46.00/52.80) and trajectory accuracy (7.28/8.55 and 1.20/1.20 versus 18.50/22.62), indicating that local physical-consistency objectives and reward-based refinement alone do not recover the same action-conditioned fidelity.
Wan~2.2 shows broad gains in the evaluated adaptation, increasing from 36.79/38.83 to \textbf{49.03/51.99}, with especially large improvements in scene consistency and motion-related metrics.
Ctrl-World and Cosmos~2.5 are included as reference world models.
These comparisons indicate that the benefits of physical alignment depend on the model architecture, with the strongest improvements in interaction fidelity and temporal consistency observed on Cosmos~3.
However, improvements in interaction fidelity and scene evolution do not necessarily coincide with the highest depth or motion-smoothness scores, which explains the slight performance drop in these metrics. 
% Moreover, absolute scores reflect the underlying generative backbone, so the most informative comparison is the gain over each matched base model, particularly on action-sensitive and long-horizon metrics.

\subsection{RQ2: Utilities for Robotic World Models}
\label{sec:rq2}

\begin{figure*}[t]
\centering
\includegraphics[width=\textwidth]{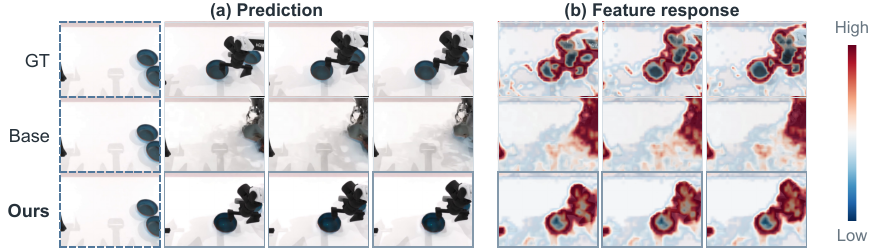}
% \vspace{-0.1cm}
\caption{\textbf{WorldPACE Prediction consistency.} WorldPACE better preserves spatial structure, with feature responses more closely aligned.}
\label{fig:alignment}
\vspace{-0.5cm}
\end{figure*}

% A learned world model supports robotic manipulation in two closely related roles: as a \textbf{simulator}, it must preserve action-conditioned dynamics over repeated interactions; as an \textbf{evaluator}, it must anticipate the physical consequences of candidate behaviours instead of reward perceptually plausible but incorrect futures. 
World models become useful for manipulation when their predictions can support \textbf{interaction simulation} and \textbf{outcome evaluation}.
The former requires realistic evolution under action sequence and enough fidelity for model-based policy learning; the latter requires correct discrimination of physical consequences, particularly when an action fails despite visually plausible motion.
We therefore examine the reliability of long-horizon predictions, correspondence to outcomes, and the downstream tasks that depend on both.

\textbf{Long-horizon Fidelity and Physical Consistency.}
A manipulation simulator must retain consistent during autoregressive prediction since each generated state becomes the condition for the next prediction. 
Figure~\ref{fig:horizon} tests this requirement on a complete trajectory.
The Base WM loses fidelity rapidly: PSNR declines from 19.63\,dB to 10.65\,dB at frame 396, while WorldPACE retains 22.84, 22.05, and 21.29\,dB.
Its SSIM is also more stable, indicating that our method extends beyond the initial conditioned segment, which is also consistent with the motivation for training PAF in long-horizon prediction.
We further complement image metrics with motion amplitude and feature-level agreement to the executed trajectory (Table~\ref{tab:longdiag}).
WorldPACE improves PSNR by 10.64\,dB and reduces LPIPS from 0.480 to 0.108; at the same time, the predicted-to-observed motion-amplitude ratio moves from 5.62 toward the ideal value of one (1.22) and spatial feature agreement improves from 0.627 to 0.782. 
The agreement across appearance and displacement magnitude suggest that the model well preserves physical dynamics in long-horizon prediction.

\textbf{Utility for Policy Learning.}
We next test whether the increased fidelity of the learned WM leads to stronger policies, using the WM as simulator during model-based reinforcement learning (MBRL)~\cite{wmpo2026}.
Table~\ref{tab:policy_rl} reports the success rates after executing the resulting policies in physical simulation or on the robot. 
On Adjust Bottle, replacing the Base WM with WorldPACE raises success from \textbf{53\% to 64\%}, upon the BC $\pi_{0.5}$ baseline (48\%). 
The gain also transfers to real-robot manipulation: success increases from \textbf{80\% to 90\%} on Stack Blocks, from \textbf{50\% to 75\%} on Picking Apples, and from \textbf{25\% to 45\%} on Tower of Hanoi. 
% The gains are especially pronounced in the multi-object and sequential tasks, where inaccurate intermediate states can contaminate later decisions. 
These results connect physical alignment to a functional benefit: by learning in world-model simulations that better preserve real interaction outcomes, policies are less exposed to misleading hallucinated transitions and achieve higher executed success.

\textbf{Evaluator utility for predicting task outcomes.}
The evaluator requires a different form of reliability: the model must predict the consequences of an existing policy without systematically imagining success. 
We compare the success rates estimated in each world model with the simulator, which supplies the GT reference (Table~\ref{tab:wm_evaluator}). 
The Base WM substantially overestimates $\pi_{0.5}$ success (96\% vs 48\% GT) and $\pi_0$ success (51\% vs 18\% GT), while underestimating DP (5\% vs 13\% GT). 
WorldPACE brings these estimates much closer to the executed rates: \textbf{52\%, 24\%, and 12\%}, respectively. 
% Across the three policies, the mean absolute success-rate deviation from GT drops from 29.7 to 3.7 percentage points, an 87.6\% reduction.
This agreement indicates that WorldPACE is a more faithful evaluator of task outcomes, especially by reducing the false optimism when a deviated rollout predicts a task success due to hallucination.
% Taken with the MBRL gains, the results demonstrate complementary improvements in the two intended uses of a learned manipulation world model.

\subsection{RQ3: Ablation and Mechanism Analysis}
\label{sec:rq3}

The ablations in Table~\ref{tab:ablation} examine how WorldPACE establishes reliable physical evidence through VEC and preserves it during recursive prediction through PAF. 
% We analyse three connected design choices: which interactions calibrate the world model, how training handles its self-generated histories, and how local features are grounded to actual physical changes.

\textbf{Calibrated physical experiences.}
We first examine whether a larger or more varied interaction dataset is sufficient for faithful world-model adaptation.
With naive rollouts without VEC, conventional SFT reaches only \textbf{26.02} overall, below the Base WM (30.03); adding PAF to the same data provides almost no gain (\textbf{26.30}), with interaction quality remaining at 20.00 in both cases.
The near absence of improvement shows that stronger temporal training cannot compensate for uninformative physical experiences. 
Replacing the data with VEC-calibrated interactions raises SFT to \textbf{31.40} and increases trajectory accuracy from 2.35 to 6.75, indicating that targeted, executed outcomes already improve the evidence available for learning action-conditioned transitions.
The distinction persists under the full recipe: value-guided calibration raises the performance over random perturbations from \textbf{40.93 to 57.47}, accompanied by interaction quality improving from 31.50 to 56.22 and subject consistency rising from 22.33 to 81.83. 
These coupled gains in action response and scene persistence distinguish VEC from generic action perturbation: VEC improves what the world model observes about physical outcomes, providing examples for the training process.

\textbf{Forcing-based Utility.}
The second factor is whether calibrated examples remain consistent during autoregressive prediction.
Relative to VEC with SFT (31.40), adding self-forcing increases the aggregate score to \textbf{41.99}, with interaction quality rising from 20.00 to 36.22 and distributional agreement (JEDi) from 8.13 to 28.57.
This indicates the additional objective optimizes the model's response to interventions, 
% Extending self-conditioned training with causal temporal prediction yields \textbf{55.47} overall and raises interaction quality to \textbf{62.16}, alongside subject and background consistency of 80.17 and 85.68. 
% The increase relative to self-forcing alone (\textbf{+13.48} overall and \textbf{+25.95} interaction quality) supports learning dynamics under the same evolving, imperfect contexts encountered at inference. 
and also explains the long-horizon behaviour in Fig.~\ref{fig:horizon}: where our method remains stable across hundreds of generated frames compared with  Base WM.
In all, self-conditioned causal training makes model prediction more consistent with calibrated experiences.

\textbf{Grounded Feature Alignment.}
Self-forcing establishes temporal robustness, but it does not guarantee the prediction aligned with the observed interaction. 
Feature-only experiments make this distinction explicit: spatial alignment increases the composite from 30.03 to \textbf{39.83} and raises subject consistency from 6.74 to 60.00; adding motion-feature alignment further improves the overall to \textbf{42.21}, subject consistency to 70.72, and motion smoothness to 88.98. 
Fig.~\ref{fig:alignment} further proves the effectiveness of feature alignment, where base model hallucinated while our method preserves the detail of objext and robot arm.
Thus, preserving local appearance alone does not recover action-responsive dynamics.
However, when spatial grounding is applied with self-forcing, the composite improves from 39.83 to 55.41, while trajectory accuracy leaps from \textbf{3.90 to 26.58}, interaction quality improves from 20.00 to 52.43, and subject consistency increases from 60.00 to 79.91.
This indicates feature supervision now constrains where the predicted manipulation evolves.
Finally, motion grounding lifts the complete method to \textbf{57.47} overall, with trajectory accuracy reaching \textbf{30.78}, and subject/background consistency rising to 81.83/88.86. 
This progression reveals complementary responsibilities: forcing sustains responsiveness to actions; spatial alignment preserves local object configurations; motion alignment constrains how those configurations evolve. 
% Figure~\ref{fig:attn_feature_alignment} further links this behaviour to learned visual representations: spatial DINO agreement increases from 0.600 to \textbf{0.907} and motion-feature agreement from 0.063 to \textbf{0.364}, with additional gains in representation CKA (+0.118) and spatial-shuffle contrast (+0.311).
\section{Conclusion}

We presented WorldPACE, a physically aligned post-training framework for reliable world models. 
To preserve physical consistency during long-horizon prediction, we propose VEC acquiring informative executed interactions, and PAF using these observations to ground long-horizon generation. 
Evaluations of prediction fidelity and downstream utility demonstrate the benefit of connecting calibrated experience with physical consistency, moving world models closer to dependable manipulation simulators and evaluators.
However, the limitation lies in visual feature alignment provides indirect supervision of contact dynamics. 
Further work could incorporate richer modality and test transfer across broader objects and interaction regimes.

\bibliographystyle{plain}
\bibliography{references}

\clearpage
\appendix
    \title{WorldPACE Appendix}

\section{Experimental Protocols}
\label{sec:supp_implementation}

WorldPACE addresses two sources of error in long-horizon prediction. Value-Guided Experience Calibration (VEC) broadens the range of outcomes seen in training. Physically Aligned Forcing (PAF) then teaches the world model to predict from its own history while preserving the spatial structure and motion observed in executions. We describe how we implement these two components and how we evaluate them in simulation and on physical robots.

\subsection{Value-Guided Experience Calibration}

Expert demonstrations concentrate on successful interactions, leaving partial and failed outcomes underrepresented. With this limited supervision, a world model can produce false successes by predicting task completion for actions that fail in execution. In main Table~3, the baseline trained on expert demonstrations predicts $96\%$ success for $\pi_{0.5}$, compared with $48\%$ in the simulator. These are policy-level success rates. VEC records the outcomes of feasible action deviations, including successful, partial, and failed interactions, so the model can learn to predict the physical consequences of the supplied actions.

We start from a publicly released $\pi_{0.5}$ policy checkpoint fine-tuned on RoboTwin and freeze the policy during collection. A value model scores proposed actions by their expected task outcome. The guidance weight $w$ controls how strongly the value gradient steers the policy toward lower-value actions. We collect guided executions at $w\in\{-0.1,-0.2,-0.4,-0.8\}$ and use $w=0$ for unguided execution. The policy and value model normalize actions separately. We express each proposal in the value model's coordinates for guidance, then convert it to absolute joint and gripper targets for execution. We retain the resulting observations and 14-dimensional action targets. The world model normalizes these targets using the action quantiles from the official training set.

Post-training samples one expert clip for every three clips from guided executions. Each clip lies within a single trajectory. For unsuccessful executions, we retain a prefix with a task-specific limit based on the durations of expert and successful guided executions. This limit is 200 frames for Adjust Bottle. We keep all frames of successful executions and all evaluation trajectories. We assign the same task and initial state to the same data split across guidance weights.

\subsection{Physically Aligned Forcing}

We use the flow-matching objective of the action-conditioned Cosmos3 model to learn the denoising dynamics. A model that learns only from recorded histories has little practice recovering from its own prediction errors. After 2,000 updates, we generate a short history with probability 0.4, using between one and five denoising steps. We keep the first observed frame as an anchor and insert the generated frames where their mean absolute RGB error relative to the recorded history is at most 0.25 on the normalized image scale. We stop gradients through this auxiliary generation and supervise the subsequent prediction with the recorded future.

Self-forcing addresses the change in context during rollout. To preserve the scene and its dynamics, we also use DINOv3, a frozen visual encoder that describes each image as a grid of patch features. We map the world model's features to the same grid and align corresponding patches by cosine similarity. We apply the same comparison to changes in features between two frames, giving more weight to patches with larger observed changes. The spatial and motion loss weights are 0.1 and 0.025 when both terms are active. We use the ViT-B/16 variant of DINOv3 and train in bfloat16 precision. Table~\ref{tab:supp_training} lists the training settings.

\begin{table}[!htbp]
\centering
\caption{\textbf{Cosmos3 post-training settings.} The multi-task runs use 20,000 optimizer updates, and the single-task ablations use a common budget of 5,000 updates.}
\label{tab:supp_training}
\begin{tabular*}{\linewidth}{@{\extracolsep{\fill}}lcc@{}}
\toprule
\textbf{Parameter} & \textbf{Multi-task} & \textbf{Single-task} \\
\midrule
Post-training updates & 20,000 & 5,000 \\
GPU count / per-GPU batch & 8 / 4 & 4 / 1 \\
Gradient accumulation / total batch & 1 / 32 & 1 / 4 \\
Expert / guided clip ratio & $1{:}3$ & $1{:}3$ \\
Learning rate / precision & $10^{-5}$ / BF16 & $10^{-5}$ / BF16 \\
Frames / history frames / actions per clip & 13 / 5 / 12 & 13 / 5 / 12 \\
Frames used for alignment & Ninth and thirteenth & Same when enabled \\
Spatial / relative motion weight & 0.1 / 0.25 & Enabled per setting \\
Forcing warmup / probability & 2,000 / 0.4 & Same when enabled \\
Auxiliary generation steps & One to five, sampled uniformly & Same when enabled \\
Context replacement threshold & 0.25 mean absolute RGB error & Same when enabled \\
\bottomrule
\end{tabular*}
\end{table}

\paragraph{Training batches and optimization.}
Table~\ref{tab:supp_training} lists optimizer updates, GPU counts and clips per GPU. Gradient accumulation is one batch per update, giving total batches of 32 clips for multi-task training and four for single-task ablations. Each batch samples expert and guided clips at $1{:}3$. The learning rate controls the optimizer step size, and BF16 denotes bfloat16 precision.

\paragraph{Temporal windows and alignment.}
Each clip contains 13 frames, five of which are context, and 12 action transitions. Feature alignment uses the ninth and thirteenth frames. The spatial weight scales patch alignment, while the relative motion weight scales the alignment of feature changes between these frames. When both are enabled, the effective weights are 0.1 and 0.025. Single-task ablations activate the terms being tested.

\paragraph{Self-generated context.}
The forcing warmup specifies the updates before generated context is introduced, and the probability specifies its subsequent sampling frequency. Auxiliary context is generated with one to five uniformly sampled denoising steps. The replacement threshold limits its mean absolute RGB error against recorded frames on the normalized scale. These settings apply to single-task ablations when self-forcing is enabled.

\subsection{WorldArena Evaluation Protocol}

For the prediction benchmark in main Table~1, we use 50 public WorldArena trajectories and 50 additional guided executions reserved for evaluation. The public set contains 25 in-distribution (IND) and 25 out-of-distribution (OOD) trajectories. The OOD evaluation combines the 25 public OOD trajectories with the 50 guided trajectories. The full evaluation combines all 100. The public trajectories provide one initial observation and the guided trajectories provide five. From that point, we condition the models on the recorded action sequence and use their own predictions as visual context. We generate at $640\times480$ and 15 frames per second, with 35 denoising steps per chunk and an exponential moving average of the trained weights.

The overall score averages 15 normalized WorldArena measures of interaction, geometry, dynamics, and visual quality. We compute JEDi similarity, which compares distributions of video features, independently for each evaluation set. We adapt PhysisForcing and PAVXploreRL to the same action-conditioned Cosmos3 backbone. PhysisForcing retains its frozen teachers and two physical-alignment objectives, each weighted 0.1, for 20,000 updates. PAVXploreRL retains its original reward, which combines video representation, visual quality, and image similarity measures, and its reward-based optimization objective. We train its rank-16 low-rank video adapters for 2,000 updates.

\subsection{Policy Learning and Evaluation Protocols}

The RoboTwin Adjust Bottle experiments in main Tables~2 and~3 use an action-conditioned Wan2.2 TI2V-5B world model. Base is trained for 20,000 updates on official demonstrations. WorldPACE uses 20,000 updates with a $1{:}3$ demonstration-to-guided-clip ratio and a 200-frame limit for unsuccessful training trajectories. It uses causal action conditioning, so predictions depend only on actions available at the prediction time, together with self-forcing and spatial and motion alignment. Both models use averaged weights and the same official action normalization.

The policy rollouts start from matching simulator resets. The world model generates $256\times256$ head-camera observations with 35 denoising steps per chunk, for up to 400 actions. For policy learning, both world-model conditions start from the same supervised $\pi_{0.5}$ policy. We use the released task-specific RoboTwin reward model to score predicted frames and task instructions during model-based reinforcement learning. The model combines visual features with a T5 text encoder through cross-attention. The same reward-model configuration is used to evaluate the frozen policies in the two world models. A predicted rollout is counted as successful if any frame receives a score of at least 0.9. Simulator success is determined separately by the task environment. The reward model is distinct from the action-value model used to guide VEC data collection.

\subsection{Physical Manipulation Tasks and Data Collection}

\begin{figure}[!htbp]
\centering
\includegraphics[width=\textwidth,trim=1.5bp 1bp 1.5bp 1bp,clip]{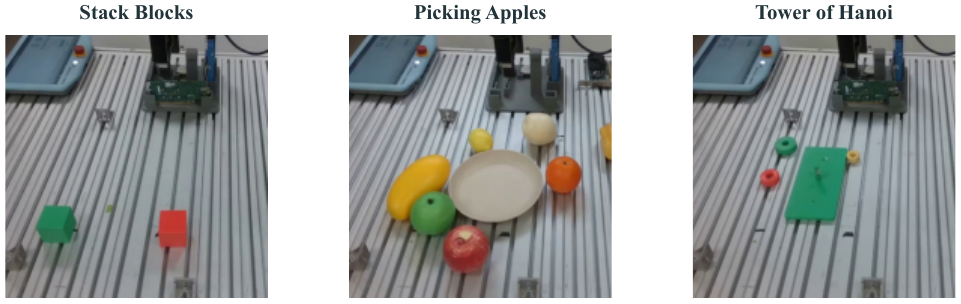}
\caption{\textbf{Physical robot settings in main Table~2.} Stack Blocks places the red box on the green box. Picking Apples places the red and then the green apple onto the plate. Tower of Hanoi places the green ring onto the green post. Images show initial observations from the fixed camera.}
\label{fig:supp_real}
\end{figure}

Figure~\ref{fig:supp_real} shows the three physical settings in main Table~2. The world model uses fixed-camera and wrist-camera images at $256\times256$ and 10\,Hz. Its seven action dimensions specify the absolute end-effector pose and gripper target. We align each observation with the latest available state and command. Guided execution adds 51 stacking and 22 apple-placement trajectories to the demonstrations, including 27 unsuccessful stacking attempts and eight unsuccessful apple-placement attempts.

\section{Additional Experimental Results}
\label{sec:supp_experiments}

\subsection{Effect of Value Guidance on Outcome Frequency and Prediction Fidelity}

Table~\ref{tab:supp_outcomes} summarizes execution success at each guidance weight. Success falls from 45.9\% without guidance to 9.6\% at $w=-0.8$. The four guided settings span a range of task completion rates, giving the world model experience with both successful and unsuccessful interactions.

\begin{table}[!htbp]
\centering
\caption{\textbf{Simulator execution outcomes by guidance weight.} Each row summarizes 1,080 executed trajectories.}
\label{tab:supp_outcomes}
\begin{tabular*}{\linewidth}{@{\extracolsep{\fill}}ccc@{}}
\toprule
\textbf{Weight} $w$ & \textbf{Successes / rollouts} & \textbf{Success rate} \\
\midrule
$0.0$ & 496/1080 & 45.9\% \\
$-0.1$ & 233/1080 & 21.6\% \\
$-0.2$ & 207/1080 & 19.2\% \\
$-0.4$ & 196/1080 & 18.1\% \\
$-0.8$ & 104/1080 & 9.6\% \\
\bottomrule
\end{tabular*}
\end{table}

A lower execution success rate describes what the policy did. To examine what a world model can predict from those actions, we hold the model at Cosmos2.5 Base trained for 20,000 updates on official demonstrations and vary only the source of the action sequence. For each guidance weight, we replay one Adjust Bottle trajectory from each of 20 shared initial states. We give the model the first five recorded frames, then predict 96 frames autoregressively at $256\times256$ with 35 denoising steps per chunk. The sampling seeds are matched across weights.

We measure peak signal-to-noise ratio (PSNR), which expresses pixel reconstruction error in decibels, and the structural similarity index (SSIM), which compares local luminance, contrast, and structure. Learned Perceptual Image Patch Similarity (LPIPS) measures distance between deep image features. Higher PSNR and SSIM and lower LPIPS indicate closer agreement.

\begin{table}[!htbp]
\centering
\caption{\textbf{Prediction fidelity under guided actions.} A fixed Cosmos2.5 Base predicts Adjust Bottle executions from 20 shared initial states. Each entry averages one score per trajectory. The horizons exclude the five observed frames. Bold marks the best score per column.}
\label{tab:supp_fidelity}
\begin{tabular*}{\linewidth}{@{\extracolsep{\fill}}cccccccccc@{}}
\toprule
 & \multicolumn{3}{c}{\textbf{24 predicted frames}} & \multicolumn{3}{c}{\textbf{48 predicted frames}} & \multicolumn{3}{c}{\textbf{96 predicted frames}} \\
\cmidrule(lr){2-4}\cmidrule(lr){5-7}\cmidrule(l){8-10}
\textbf{Weight} $w$ & PSNR $\uparrow$ & SSIM $\uparrow$ & LPIPS $\downarrow$ & PSNR $\uparrow$ & SSIM $\uparrow$ & LPIPS $\downarrow$ & PSNR $\uparrow$ & SSIM $\uparrow$ & LPIPS $\downarrow$ \\
\midrule
$0.0$ & \textbf{20.40} & \textbf{0.8826} & \textbf{0.1120} & \textbf{15.87} & \textbf{0.7749} & \textbf{0.2040} & \textbf{13.47} & \textbf{0.7040} & \textbf{0.2867} \\
$-0.1$ & 20.38 & 0.8809 & 0.1127 & 15.69 & 0.7701 & 0.2101 & 13.19 & 0.6962 & 0.2985 \\
$-0.2$ & 20.10 & 0.8783 & 0.1175 & 15.46 & 0.7661 & 0.2160 & 12.96 & 0.6882 & 0.3085 \\
$-0.4$ & 19.38 & 0.8720 & 0.1244 & 15.08 & 0.7605 & 0.2194 & 12.69 & 0.6826 & 0.3132 \\
$-0.8$ & 17.35 & 0.8567 & 0.1542 & 13.85 & 0.7474 & 0.2480 & 11.71 & 0.6667 & 0.3490 \\
\bottomrule
\end{tabular*}
\end{table}

In Table~\ref{tab:supp_fidelity}, stronger guidance reduces fidelity by all three measures at every horizon. For $w=-0.8$ relative to unguided execution, the SSIM gap grows from 0.0258 to 0.0373 and the LPIPS gap grows from 0.0422 to 0.0623 between 24 and 96 frames. The PSNR gap narrows from 3.05 to 1.75\,dB. The harder actions therefore have a growing effect on structural and perceptual agreement over this prediction interval.

\subsection{Long-Horizon Prediction Fidelity}

\begin{figure}[!htbp]
\centering
\includegraphics[width=\textwidth,trim=1.5bp 1bp 1.5bp 1bp,clip]{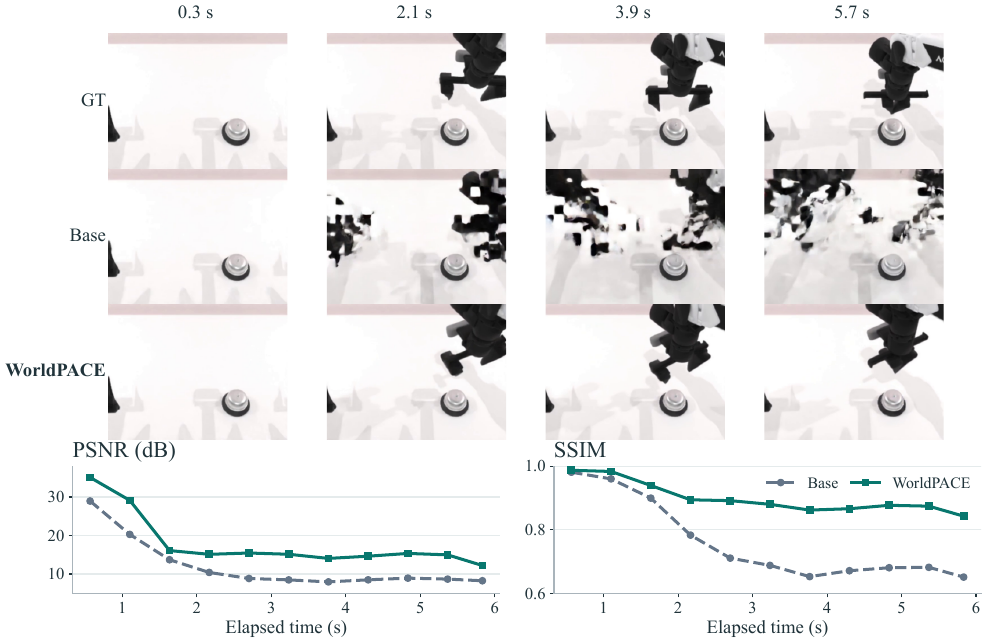}
\caption{\textbf{Prediction during a bell interaction.} Each point summarizes up to eight consecutive frames and is placed at the center of its window. The curves cover all 86 predicted frames. PSNR uses the mean squared RGB error within each window.}
\label{fig:supp_bell}
\end{figure}

Long-horizon errors matter when they change the predicted interaction. Figure~\ref{fig:supp_bell} illustrates this effect on a bell-pressing trajectory. The two Cosmos3 models replay the same actions, and the recorded execution serves as ground truth (GT). As the arm approaches the bell, Base loses the shape of the gripper. The WorldPACE prediction remains closer to the recording. Between 1.6 and 2.7 seconds, the window PSNR advantage grows from 2.38 to 6.61\,dB. In the final window, PSNR rises from 8.25 to 12.21\,dB and SSIM from 0.651 to 0.843.

\begin{figure}[!htbp]
\centering
\includegraphics[width=\textwidth,trim=1.5bp 1bp 1.5bp 1bp,clip]{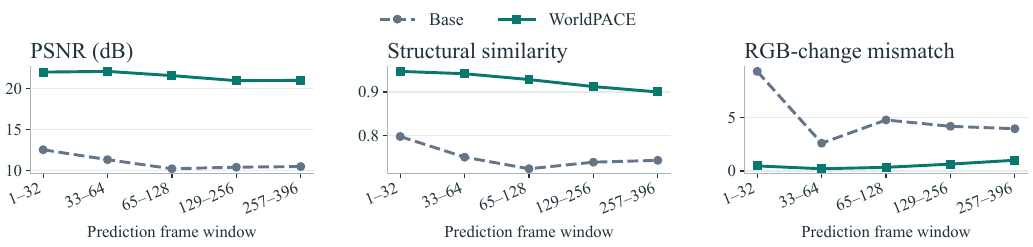}
\caption{\textbf{Fidelity in separate prediction windows.} Each point averages 12 Adjust Bottle executions. RGB-change mismatch compares the amount of frame-to-frame change in the predicted and recorded windows.}
\label{fig:supp_windows}
\end{figure}

The example motivates a longer test of how errors evolve once the model must rely on its own predictions. We extend main Figure~3 using Cosmos2.5 and 12 unsuccessful Adjust Bottle executions from an earlier collection, with two guidance weights for each of six shared initial states. In this earlier evaluation, context actions are zero-padded for all models. Figure~\ref{fig:supp_windows} reports scores in separate, non-overlapping windows. This makes it possible to see errors that accumulate late in the rollout. Alongside PSNR and SSIM, we measure how much successive frames change in their RGB values. For each generated chunk, we take the absolute difference between the mean change in the prediction and in the recording, then average across the chunks in a window. The resulting score describes disagreement in the amount of visual change. WorldPACE retains higher PSNR and SSIM and lower RGB-change mismatch in the later windows.

\begin{table}[!htbp]
\centering
\caption{\textbf{Paired changes over 396 frames.} Differences are WorldPACE minus Base. A 95\% confidence interval resamples six initial states, retaining both guidance variants for each selected state. The intervals describe variation across these initial states and do not include variation across training runs.}
\label{tab:supp_horizon_ci}
\begin{tabular*}{\linewidth}{@{\extracolsep{\fill}}lcc@{}}
\toprule
\textbf{Metric} & $\Delta$ & 95\% cluster CI \\
\midrule
PSNR (dB) & 10.6440 & [10.3202, 10.9320] \\
SSIM & 0.1734 & [0.1715, 0.1757] \\
LPIPS & -0.3722 & [-0.3854, -0.3565] \\
RGB mismatch & -3.9905 & [-4.2962, -3.6302] \\
\bottomrule
\end{tabular*}
\end{table}

\begin{figure}[!htbp]
\centering
\includegraphics[width=\textwidth]{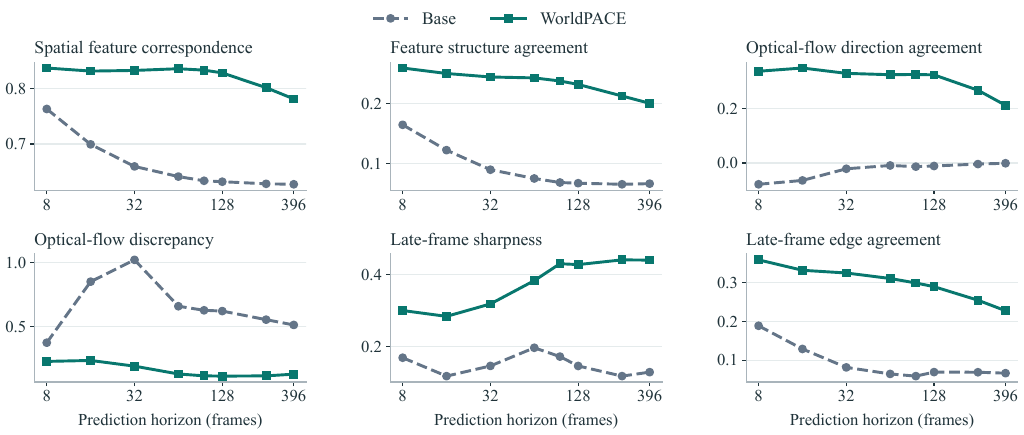}
\caption{\textbf{Structure, motion, and late-frame detail.} Each point summarizes a prediction prefix on the same 12 Adjust Bottle executions. Higher is better except for optical-flow discrepancy.}
\label{fig:supp_horizon_feature}
\end{figure}

At 396 frames, WorldPACE improves PSNR by 10.64\,dB and reduces LPIPS by 0.372 (Table~\ref{tab:supp_horizon_ci}). To understand what remains aligned, Figure~\ref{fig:supp_horizon_feature} separates structure, motion, and late-frame detail. For structure, spatial correspondence measures similarity between DINO features at corresponding locations. Structural agreement compares patterns of similarity within the two feature maps. For motion, optical flow estimates 2D image displacement between frames. We compare the predicted and recorded flow vectors by their directional cosine and endpoint discrepancy. The final two panels quantify sharpness, which reflects fine image detail, and edge agreement with the recording near the end of each horizon. The larger feature similarities and smaller flow discrepancy indicate that the improvement extends to where image content moves, as well as to its appearance.

\subsection{Spatial and Temporal Feature Alignment}

\begin{figure}[!htbp]
\centering
\includegraphics[width=\textwidth]{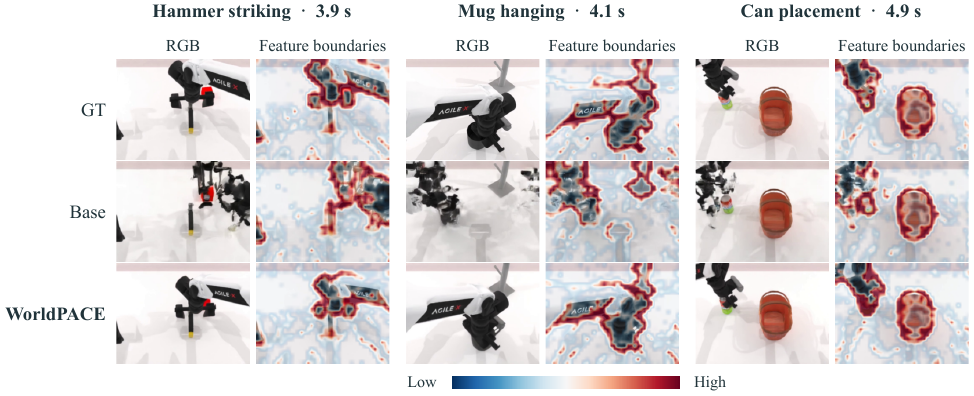}
\caption{\textbf{Feature boundaries in generated rollouts.} Synchronized examples from hammer striking, mug hanging, and can placement. Each pair of columns shows a recorded or predicted frame and its DINO feature boundaries. Colors use the same scale across all panels.}
\label{fig:supp_hammer}
\end{figure}

We first examine how structure appears in the generated images. Figure~\ref{fig:supp_hammer} shows three interactions in which the model must preserve the arm and manipulated objects as they move. The overlays mark changes between neighboring DINO patch features within each frame. Strong responses often trace boundaries such as the wrist, gripper, or object edge. A shared color scale makes the responses comparable across predictions and recordings.

We then test whether the world model itself represents these spatial and temporal relationships. We feed Base and WorldPACE the same recorded inputs with the same three noise draws on each of eight evaluation trajectories. This controls input differences when comparing model representations. Table~\ref{tab:supp_representation} reports four complementary measures against features from the frozen visual encoder.

\begin{table}[!htbp]
\centering
\caption{\textbf{Agreement between model and reference features.} Base and WorldPACE receive the same noisy inputs. Higher values indicate closer agreement. $\Delta$ is WorldPACE minus Base. Paired 95\% confidence intervals (CIs) resample the eight evaluation trajectories.}
\label{tab:supp_representation}
\begin{tabular*}{\linewidth}{@{\extracolsep{\fill}}lcccc@{}}
\toprule
\textbf{Agreement measure} & Base & \textbf{Ours} & $\Delta$ & 95\% paired CI \\
\midrule
Linear centered kernel alignment & .4089 & \textbf{.5273} & \textbf{+.1184} & [+.1011,\,+.1344] \\
Projected feature cosine similarity & .6001 & \textbf{.9068} & \textbf{+.3067} & [+.2929,\,+.3230] \\
Spatial correspondence margin & .0869 & \textbf{.3979} & \textbf{+.3110} & [+.2922,\,+.3301] \\
Temporal feature-change similarity & .0629 & \textbf{.3639} & \textbf{+.3010} & [+.2418,\,+.3551] \\
\bottomrule
\end{tabular*}
\end{table}

\paragraph{Representation similarity.}
Linear centered kernel alignment (CKA) compares the geometry of the two feature spaces. We center each feature matrix across spatial tokens, compute its matrix of pairwise token similarities, and take the normalized inner product between the two similarity matrices. We use native model features and resample the reference patches to the same grid. CKA increases from 0.409 to 0.527. We also measure projected feature cosine similarity, the average directional agreement between the model and reference feature vectors at corresponding patches. Both models use the same projection learned during WorldPACE training, so this measure depends on the projected feature space. The CKA result complements it by measuring agreement before projection.

\paragraph{Spatial specificity and temporal agreement.}
To test whether projected agreement depends on location, we subtract the mean cosine with shuffled reference patches from the mean cosine with spatially corresponding patches. This spatial correspondence margin rises from 0.087 to 0.398. Finally, temporal feature-change similarity takes the cosine between two difference vectors at each location. One vector is the model feature change between the two evaluated frames and the other is the change in the corresponding reference features. Its increase from 0.063 to 0.364 indicates closer agreement in how local features evolve.

\begin{figure}[!htbp]
\centering
\includegraphics[width=\textwidth]{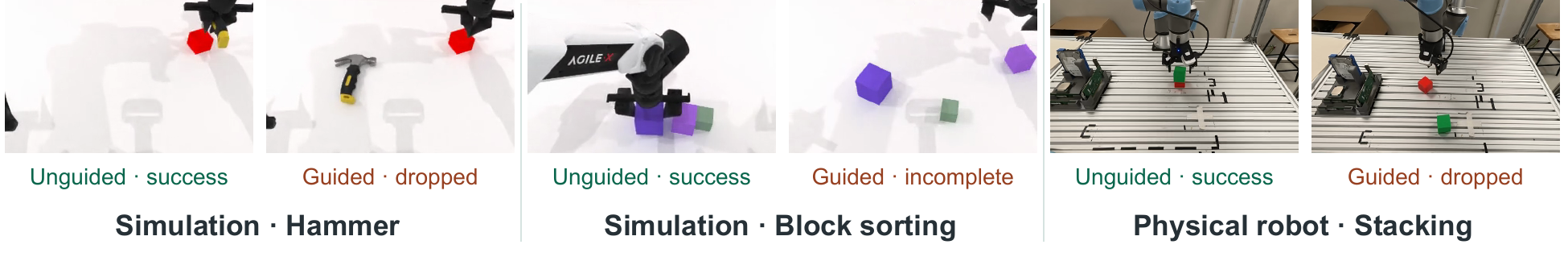}
\caption{\textbf{Outcomes of guided and unguided executions.} For each simulator task, both executions share the same initial state and are shown at the same elapsed time. Guidance weights are $-0.1$ for hammer striking and $-0.8$ for block sorting. The physical stacking executions have different initial block positions and stacking directions. The unguided attempt stacks the green block on the red block, while the guided attempt drops the red block.}
\label{fig:supp_guided_outcomes}
\end{figure}

\subsection{Generalization across Evaluation Distributions}

Table~\ref{tab:supp_splits} shows where the overall gains in main Table~1 arise. The gain is 1.84 points on the public in-distribution trajectories, 14.31 points on the public out-of-distribution trajectories, and 17.38 points on the additional guided executions. The per-metric results in main Table~1 qualify this overall gain. Interaction quality, instruction following, and subject and background consistency show especially large gains on the OOD set. Depth accuracy and motion smoothness decline, so the composite improvement reflects a shift in the profile of prediction quality.

\begin{table}[!htbp]
\centering
\caption{\textbf{Cosmos3 overall score by evaluation set.} Counts in parentheses give the number of trajectories. Each set is scored independently. Differences are in score points.}
\label{tab:supp_splits}
\begin{tabular*}{\linewidth}{@{\extracolsep{\fill}}lccc@{}}
\toprule
\textbf{Subset} & \textbf{Base} & \textbf{Ours} & $\Delta$ \\
\midrule
Public IND (25) & 30.56 & \textbf{32.40} & +1.84 \\
Public OOD (25) & 36.14 & \textbf{50.45} & +14.31 \\
Public (50) & 33.72 & \textbf{41.78} & +8.07 \\
Guided (50) & 31.32 & \textbf{48.69} & +17.38 \\
\midrule
Combined OOD (75) & 33.28 & \textbf{50.10} & +16.82 \\
All (100) & 33.03 & \textbf{46.36} & +13.33 \\
\bottomrule
\end{tabular*}
\end{table}

\subsection{Execution Outcomes under Value Guidance}
Figure~\ref{fig:supp_guided_outcomes} illustrates outcomes from simulated and physical executions. In the simulator, the guided policy drops the hammer or leaves the blocks unsorted, while the corresponding unguided executions succeed. On the physical robot, the unguided execution completes a green-on-red stack, while the guided execution drops the red block. The physical attempts have different initial configurations and stacking directions. These examples illustrate distinct outcomes observed during interaction.

\newpage
\subsection{Ablation of Post-Training Components}

The ablations in main Table~5 examine 37 Adjust Bottle trajectories. Spatial and motion alignment raise subject consistency to 70.72, while interaction quality stays at 20.00. Interaction quality is 36.22 for self-forcing and 52.43 for the setting labeled self-forcing with spatial alignment. The full profiles show variation across configurations in both appearance and interaction metrics. WorldPACE reaches 56.22 in interaction quality and 57.47 overall. The evaluation covers one task, with two public and 35 guided trajectories; it therefore isolates behavior on this task rather than establishing the same component effects across all benchmark tasks.

\end{document}